\documentclass{article}
\usepackage{spconf,amsmath,graphicx}
\usepackage{multirow}
\usepackage{algpseudocode}
\usepackage{algorithm}
\usepackage{algcompatible}
\usepackage{booktabs}
\usepackage[table]{xcolor} %
\usepackage{graphicx}      %
\usepackage{hyperref}
\usepackage{amssymb}
\usepackage[capitalize]{cleveref}
\usepackage{eso-pic}
\usepackage{float}
\usepackage{pdfpages}

\newcommand{\ieeenotice}{\copyright~2026 IEEE. Personal use of this material is permitted. Permission from IEEE must be obtained for all other uses, in any current or future media, including reprinting/republishing this material for advertising or promotional purposes, creating new collective works, for resale or redistribution to servers or lists, or reuse of any copyrighted component of this work in other works.}
\newcommand{\ieeecitation}{This is the accepted version. Published version: D.-K. Ngo, H.-P. Do, and C.-C. Huang, ``Multi-Light Relightable Gaussian Splatting with Phong Reflectance from In-the-Wild Images,'' in \textit{2026 IEEE International Conference on Image Processing (ICIP)}, 2026, pp. 1--6, doi: \href{https://doi.org/10.1109/ICIP61757.2026.11629888}{10.1109/ICIP61757.2026.11629888}.}

\title{Multi-Light Relightable Gaussian Splatting with Phong Reflectance from in-the-wild images}

\name{Duy-Khanh Ngo$^{1}$ \qquad Huu-Phu Do$^{1}$ \qquad Ching-Chun Huang\sthanks{Corresponding author.}$^{1}$}
\address{$^{1}$Department of Computer Science, National Yang Ming Chiao Tung University, Taiwan}

\begin{document}
\AddToShipoutPictureBG*{\AtPageLowerLeft{\hspace*{\dimexpr1in+\oddsidemargin\relax}\raisebox{5mm}{\parbox[b]{\textwidth}{\footnotesize\centering\ieeenotice\\ \ieeecitation}}}}

\maketitle
\newcommand{\best}[1]{\textcolor{red}{\textbf{#1}}}
\newcommand{\secbest}[1]{\textbf{#1}}

\begin{figure*}[t]
    \centering
    \includegraphics[width=\textwidth]{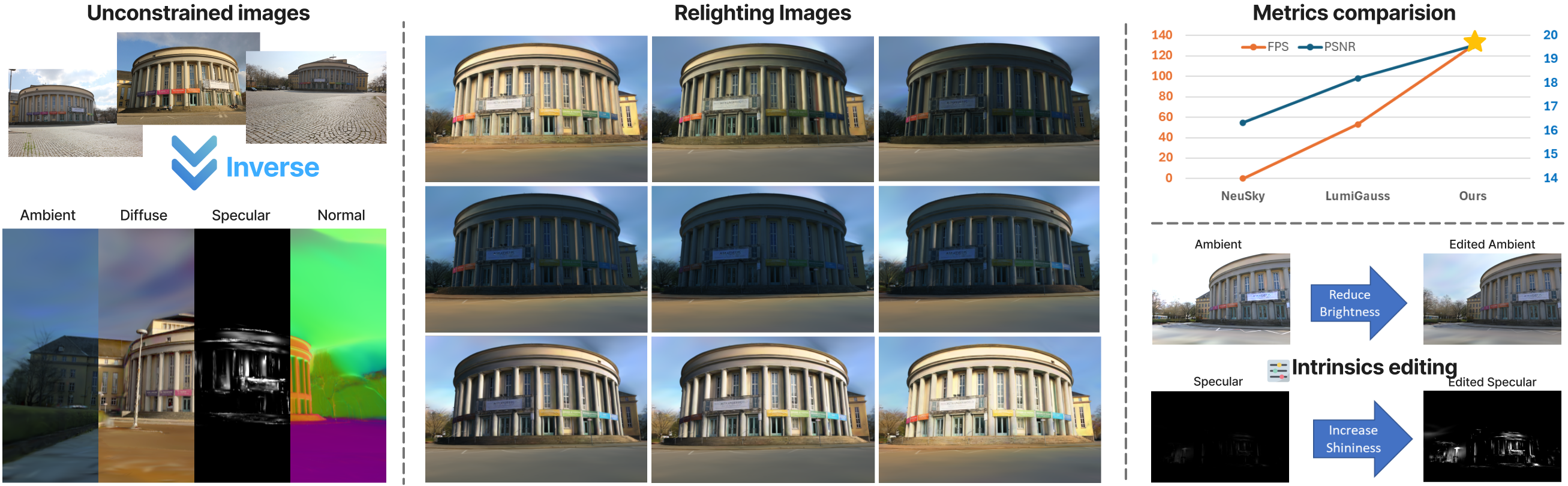}
    \caption{
    \textbf{Overview of MR-GS.} Our framework achieves high-fidelity 3D scene relighting from in-the-wild imagery by leveraging a Phong-based inverse rendering pipeline. MR-GS enables realistic relighting under novel illumination (middle) and interactive material editing (bottom-right). Compared to state-of-the-art methods, MR-GS delivers superior visual quality and efficiency, achieving higher PSNR while rendering $2.45\times$ faster (top-right).}
    \label{fig:fig1}
\end{figure*}

\begin{abstract}

Reconstructing relightable 3D scenes from in-the-wild photo collections is highly ill-posed due to uncontrolled illumination and inconsistent capture conditions.
Existing inverse rendering-based frameworks capture complex illumination with environment maps, which remains fundamentally under-determined and unstable for in-the-wild setting.
To this end, we introduce Multi-Light Relightable Gaussian Splatting (MR-GS) - a physically grounded relighting framework from in-the-wild images - that approximates illumination with multiple light sources and represents scene attributes with the simple yet effective Phong Reflectance model. 
Additional physics-aware regularizations are introduced to ensure correct and realistic material-lighting decomposition. Experiments on the NeRF-OSR benchmark demonstrate that MR-GS outperforms state-of-the-art methods in both quantitative and qualitative evaluations, while achieving a significantly higher rendering speed.

\end{abstract}

    
\section{Introduction}
\label{sec:intro}

Reconstructing high-fidelity \textit{\textbf{relightable 3D outdoor scenes from in-the-wild images}} remains challenging due to substantial variations in camera viewpoints and illumination conditions.
Existing works can be divided into implicit and explicit relighting approaches based on their illumination modeling.
Implicit methods use per-image embeddings to represent image lighting in the latent space, learned by expressive neural networks to relight the scene
\cite{martin2021nerf, chen2022hallucinated, zhang2024gaussian, kulhanek2024wildgaussians, dahmani2024swag}. Although capable of flexible appearance editing, the lack of an explicit physical model hinders interpretability and intuitive relighting control.
Conversely, explicit inverse-rendering-based approaches \cite{rudnev2022nerf, kaleta2025lumigauss, li2022neulighting, bi2024gs3, zeng2023relighting, srinivasan2021nerv, he2024metags} jointly recover extrinsic illumination — typically represented by an environment map (Env Map) — and surface physical properties by optimizing explicit reflection models \cite{kajiya1986rendering,bui1975illumination}. By modeling the fundamental physical interaction between light and geometry, these methods enable more intuitive relighting by manually adjusting or directly swapping to novel Env Maps.

While Env Maps are widely used in computer graphics to capture complex illumination, their application in the context of inverse rendering for in-the-wild 3D reconstruction presents significant challenges. A primary limitation is the reliance on Spherical Harmonics (SH) for lighting representation, which imposes a restrictive trade-off: low-order SH lose high-frequency details, while higher orders incur exponentially increasing optimization complexity. Furthermore, achieving high-fidelity relighting typically requires dense sampling, leading to substantial computational overhead. Finally, Env Map is unintuitive for manual manipulation, as the coupled nature of its coefficients makes it difficult for common users to perform precise edits.

We introduce Multi-Light Relightable Gaussian Splatting (MR-GS), a framework for explicit relighting of in-the-wild images that leverages the simplicity and efficiency of the \textbf{Blinn–Phong Reflectance Model}~\cite{blinn1977models,bui1975illumination} together with \textbf{Multi-Light Parameterization} to capture complex illumination via multiple light sources.
Specifically, each Gaussian is endowed with Phong-based intrinsic attributes to capture scene reflectance.
To represent complex illumination, we approximates light as multiple independent light sources, which can maintain high-frequency lighting features through independent sources while bypassing the need for computationally expensive sampling of Env Maps. By incorporating \textbf{Physics-aware Regularizations} to guide the estimation process, MR-GS bridges the gap between illumination and intrinsic properties, achieving physically plausible relighting with exceptional rendering speeds.
Our main contributions are summarized as follows:
\begin{enumerate}
    \item We propose MR-GS, a Phong-based relighting model that uses 
    Multi-Light approximation
    for efficient in-the-wild relighting.
    \item Each Gaussian is equipped with Phong intrinsic attributes, and illumination is explicitly modeled using multiple local lights.
    \item We enforce physically consistent relighting via our physics-aware regularizations, stabilizing the material-lighting disentanglement.
    \item MR-GS achieves superior overall relighting performance, while offering significantly faster rendering.
\end{enumerate}

\vspace{-2mm}
\section{PRELIMINARIES}
\label{sec:preliminaries}

\subsection{2D Gaussian Splatting.}
\label{par:2dgs}

Gaussian Splatting \cite{kerbl20233d} represents 3D scenes with a set of Gaussian primitives, each defined by its position $\mathbf{x}^i$, color $\mathbf{c}^i$, opacity $\alpha^i$, and a 3D covariance $\mathbf{\Sigma}^i$. For rendering, these primitives are projected into 2D screen space as $\mathbf{\Sigma}' = \mathbf{J} \mathbf{W} \mathbf{\Sigma} \mathbf{W}^T \mathbf{J}^T$, where $\mathbf{W}$ and $\mathbf{J}$ denote the camera transform and Jacobian of perspective projection, respectively. Finally, the pixel color $\mathbf{C}$ is computed by depth-sorting overlapping Gaussians and performing alpha-blending:
\begin{equation}
\mathbf{C} = \sum_{i \in \text{sorted}} \mathbf{c}^i \alpha^i \prod_{j=1}^{i-1} (1 - \alpha_j).
\label{eq:alpha_blend}
\end{equation}

Since accurate surface normals $\mathbf{n}$ are essential for physically based relighting, we adopt 2DGS \cite{huang20242d} as our underlying representation for reliable normal estimation.

\vspace{-2mm}
\subsection{Blinn-Phong Reflection Model.}

Blinn-Phong Reflection Model \cite{blinn1977models} is a simple reflection model that analytically approximates surface reflectance by decomposing it into non-directional component (ambient) and directional components (diffuse \& specular).
Formally, the reflected color $\mathbf{I}$ under $N$ directional light sources is defined as:
\begin{align}
\mathbf{I} 
&= \mathbf{I}_a + \sum_{i=1}^{N} \left(\mathbf{I}_d^i + \mathbf{I}_s^i \right) \nonumber\\
&= \mathbf{k}_a \mathbf{L}_a + \sum_{i=1}^{N} 
\left[
\mathbf{k}_d \mathbf{L}_d^i (\mathbf{n} \cdot \mathbf{L}_{\text{dir}}^i)
+ \mathbf{k}_s \mathbf{L}_s^i (\mathbf{n} \cdot \mathbf{h}^i)^{\alpha}
\right],
\label{eq:phong_model}
\end{align}
where $\mathbf{k}_a$, $\mathbf{k}_d$, and $\mathbf{k}_s$ are the ambient, diffuse, and specular coefficients, and 
$\mathbf{L}_a$, $\mathbf{L}_d^i$, and $\mathbf{L}_s^i$ represent the corresponding light intensities.
$\mathbf{L}_\text{dir}^i$ is the directional vector of the $i^{th}$ light source, 
$\mathbf{h}^i = (\mathbf{\omega_o} + \mathbf{L}_\text{dir}^i)/\|\mathbf{\omega_o} + \mathbf{L}_\text{dir}^i\|$ is the halfway vector between view $\mathbf{\omega_o}$ and $\mathbf{L}_\text{dir}^i$, 
$\mathbf{n}$ denotes the surface normal, and $\alpha$ controls surface shininess.

\vspace{-1mm}
\section{Proposed Method}
\label{sec:method}
\begin{figure}
    \centering
    \includegraphics[width=0.8\linewidth]{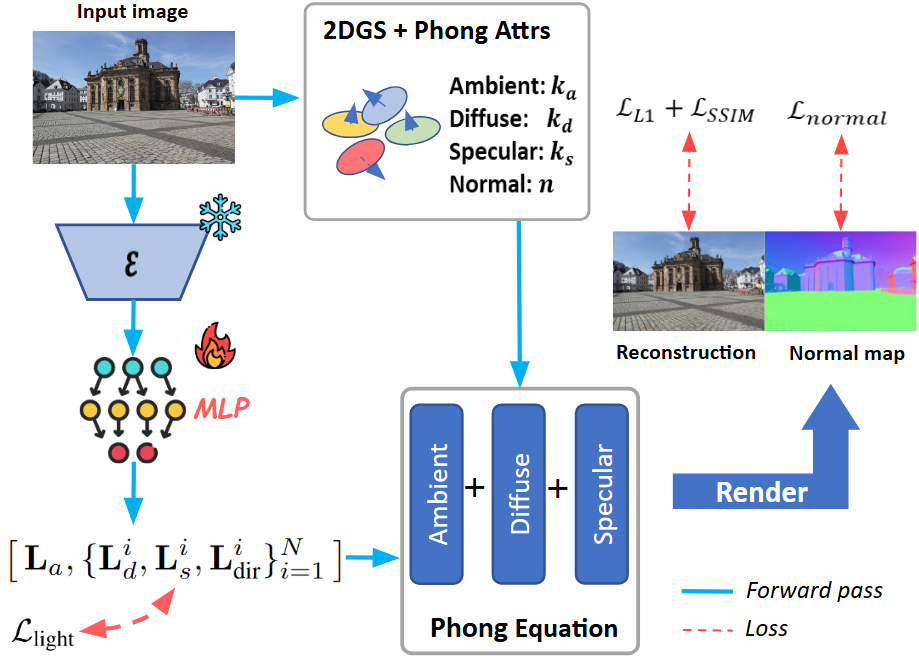}
    \caption{\textbf{Training Pipeline -} The relightable Gaussians and the Lighting Estimation Module are jointly optimized to reconstruct the input images, supported by physically-constrained regularizations to ensure consistent and realistic relighting.}
    \label{fig:fig2}
\vspace{-3mm}
\end{figure}

Given a set of in-the-wild images $\{\mathbf{D}^m\}_{m=1}^{M}$ capturing a target scene, our framework MR-GS aims to decompose the scene into its intrinsic properties and extrinsic illumination.
As shown in \cref{fig:fig2}, MR-GS models these components via 2 key parts: Phong-based Gaussian Splatting (\cref{subsection:phong_gs}) represents scene intrinsic materials, while the extrinsic illumination, approximated by multiple light sources, is estimated by the Lighting Estimation Module (\cref{subsection:lighting}).
Finally, the entire pipeline is jointly optimized to reconstruct input images, guided by our physics-aware loss (\cref{subsection:losses}).

\subsection{Phong-based Gaussian Splatting}
\label{subsection:phong_gs}
We adopt the efficient 2DGS as our underlying relightable 3D representation, endowing each Gaussian primitive with Phong-based intrinsic coefficients $\{\mathbf{k}_a, \mathbf{k}_d, \mathbf{k}_s\}$ and normals $\mathbf{n}$. These attributes are optimized to explicitly interact with the estimated lighting parameters $\{\mathbf{L}_a, \mathbf{L}_d, \mathbf{L}_s, \mathbf{L}_{\text{dir}}\}$ (\cref{subsection:lighting}), allowing the final reflected color $\mathbf{c}^i$ to be computed via the analytical Phong formulation (\cref{eq:phong_model}).

\vspace{-3mm}
\subsection{Lighting Estimation}
\label{subsection:lighting}

\textbf{Lighting Parameterization.}
The user-provided reference image $\mathbf{D}_{\text{ref}}$ defines the target illumination \textbf{L} for relighting. 
To be compatible with the Phong formulation, the lighting \textbf{L} can be parameterized as:
\begin{equation}\label{eq:light_estimate}\mathbf{L} = [\mathbf{L}_a, \mathbf{L}_d, \mathbf{L}_s, \mathbf{L}_{\text{dir}}],
\end{equation}
where $\mathbf{L}_a, \mathbf{L}_d, \mathbf{L}_\text{dir} \in \mathbb{R}^3$ denote the ambient, diffuse and direction of the lighting and $\mathbf{L}_s \in \mathbb{R}^1$ is the specular intensity. Physically, $\mathbf{L}_a$ accounts for the global, non-directional lighting, while $\mathbf{L}_d$ and $\mathbf{L}_s$ describe directional components responsible for surface shading and specular highlights.

To estimate \textbf{L} from image $\mathbf{D}_{\text{ref}}$, we employ a Lighting Estimation Module (LEM) composed of an
encoder $\mathcal{E}$ to extract global visual cues and an MLP $\theta$ that estimates lighting $\mathbf{L}$:
\begin{equation}
    \mathbf{L} = \theta(\mathcal{E}(\mathbf{D}_{\text{ref}})).    
\end{equation}

\noindent\textbf{Multi-Light Approximation.}
To better approximate spatially complex illumination, the global lighting is represented as a combination of multiple light sources.
The output of LEM's $\theta$ is thus extended from a \textit{single} into $N$ sets of directional lighting parameters, corresponding to $N$ directional light sources.
Consequently, \cref{eq:light_estimate} is extended as:
\begin{align}
    \mathbf{L}  &= \big[\, \mathbf{L}_a, \{ \mathbf{L}^i_d, \mathbf{L}^i_s, \mathbf{L}^i_{\text{dir}} \}_{i=1}^{N} \,\big] = \theta\!\left(\mathcal{E}(\mathbf{D}_{\text{ref}})\right).
    \label{eq:light_estimate_multi}
\end{align}
Further details on the LEM are provided in supplementary.

\vspace{-3mm}
\subsection{Physics-aware Regularization}
\label{subsection:losses}

While the ambient term captures the global tone of the scene, the diffuse term governs the dynamic color variations essential for realistic relighting as the light changes. Thus to stabilize the material-lighting disentanglement and ensure realistic relighting, we propose 3 physics-aware regularizations.

\noindent\textbf{Diffuse Regularization.} Sunlight typically has neutral chromaticity and is close to unit intensity. Therefore the diffuse illumination $\mathbf{L}_d$ can be regularized toward neutral white color:
\begin{equation}
    \mathcal{L}_{\text{white}} = \|\mathbf{L}_d - (1, 1, 1)\|_2^2.
\end{equation}

\noindent\textbf{Directional Consistency Loss.} Outdoor lighting diffused by the sky has similar intensity across multiple directions, thus we minimize the variance of diffuse lighting $\mathbf{L}_d^i$:
\begin{equation}
    \mathcal{L}_{\text{var}} = \frac{1}{N}\sum_{i=1}^N \|\mathbf{L}_d^i - \bar{\mathbf{L}}_d\|_2^2, \quad \bar{\mathbf{L}}_d = \frac{1}{N}\sum_{i=1}^N \mathbf{L}_d^i.
\end{equation}
This encourages light sources to share a coherent chromatic tone, preventing color shifting during light rotation.

\noindent\textbf{Normal Loss.} Inverse rendering methods often misleads optimization into "baking" lighting variations into surface normals rather than material properties. To prevent this, we distill a pre-trained normal estimator to provide pseudo-ground-truth normal maps $\mathbf{N}$. The normal loss is:
\begin{equation}
    \mathcal{L}_{\text{n}} = \|(1 - \mathbf{M}_{sky}) \odot (\mathbf{N} - \hat{\mathbf{N}})\|_1,
\end{equation}
where $\hat{\mathbf{N}}$ is the rendered normal map and $\mathbf{M}_{sky}$ masks unreliable sky regions.

\noindent\textbf{Overall Objective.} We jointly optimize the pipeline to reconstruct input images while satisfying our physical constraints:
\begin{equation}
    \mathcal{L}_{\text{total}} = (1 - \lambda) \mathcal{L}_{\text{L1}} + \lambda \mathcal{L}_{\text{SSIM}} + 
    \mathcal{L}_{\text{light}} +
    \lambda_{\text{n}} \mathcal{L}_{\text{n}},
\label{eq:loss_all}
\end{equation} 
\begin{equation}
    \mathcal{L}_{\text{light}}=
    \lambda_\text{var}\mathcal{L}_{\text{var}} + \lambda_\text{white}\mathcal{L}_{\text{white}}, 
\end{equation}
where $\lambda=0.2, \lambda_\text{white}=0.03,\lambda_\text{var}=0.01, \lambda_\text{n}=0.1$.

\begin{figure*}[!t]
    \centering
    \includegraphics[width=0.75\textwidth, height=6cm]{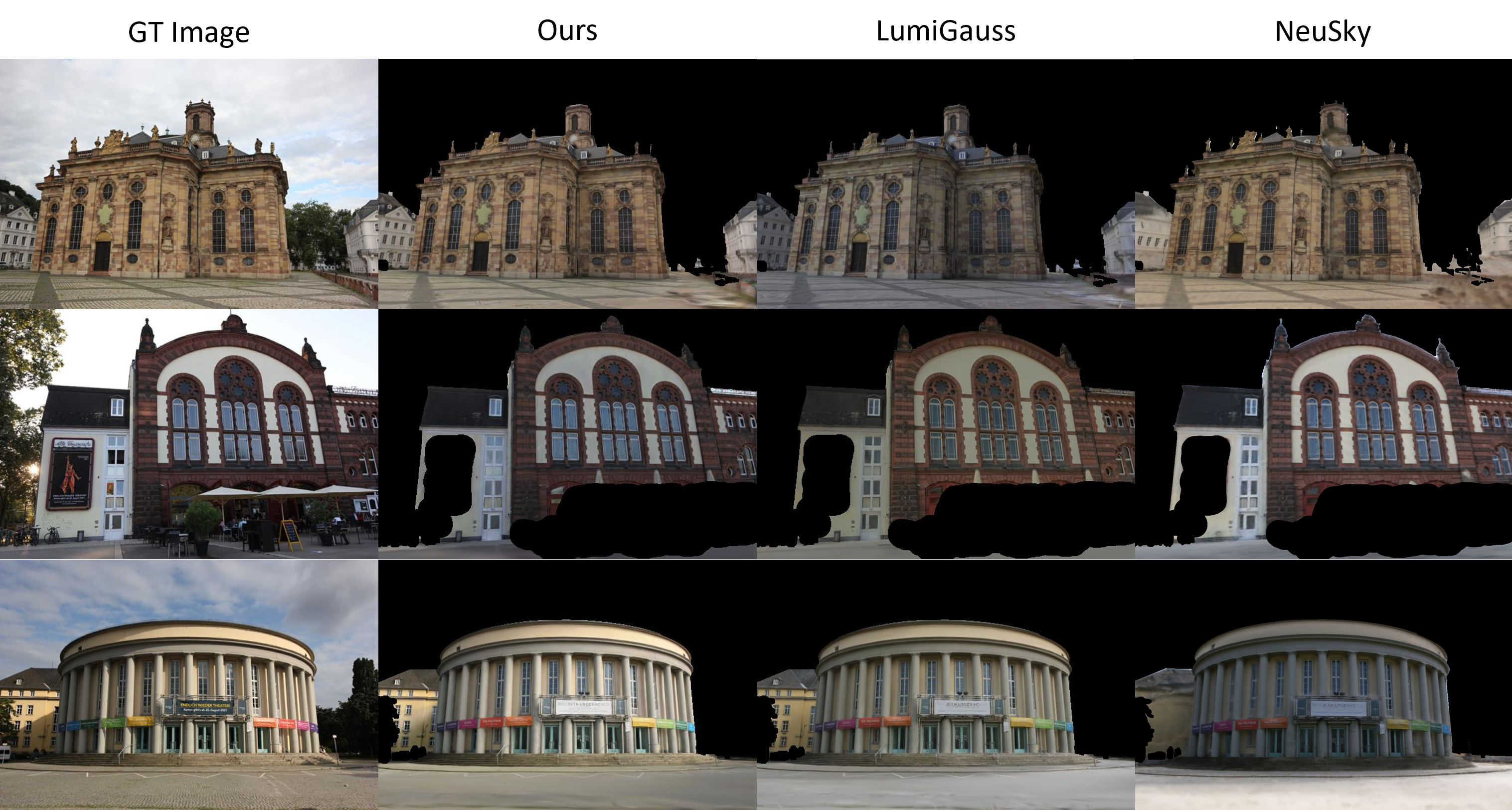}
    \caption{\textbf{Qualitative Comparison.} 
    Reconstruction results of MR-GS and baselines on test views, with the sky regions and dynamic objects masked out for fair comparison. 
    MR-GS provides significantly closer appearance compared to other methods. 
    }
    \label{fig:reconstruction}
\end{figure*}

\begin{figure}[!]
\vspace{-3mm}
    \centering
    \includegraphics[width=0.9\linewidth]{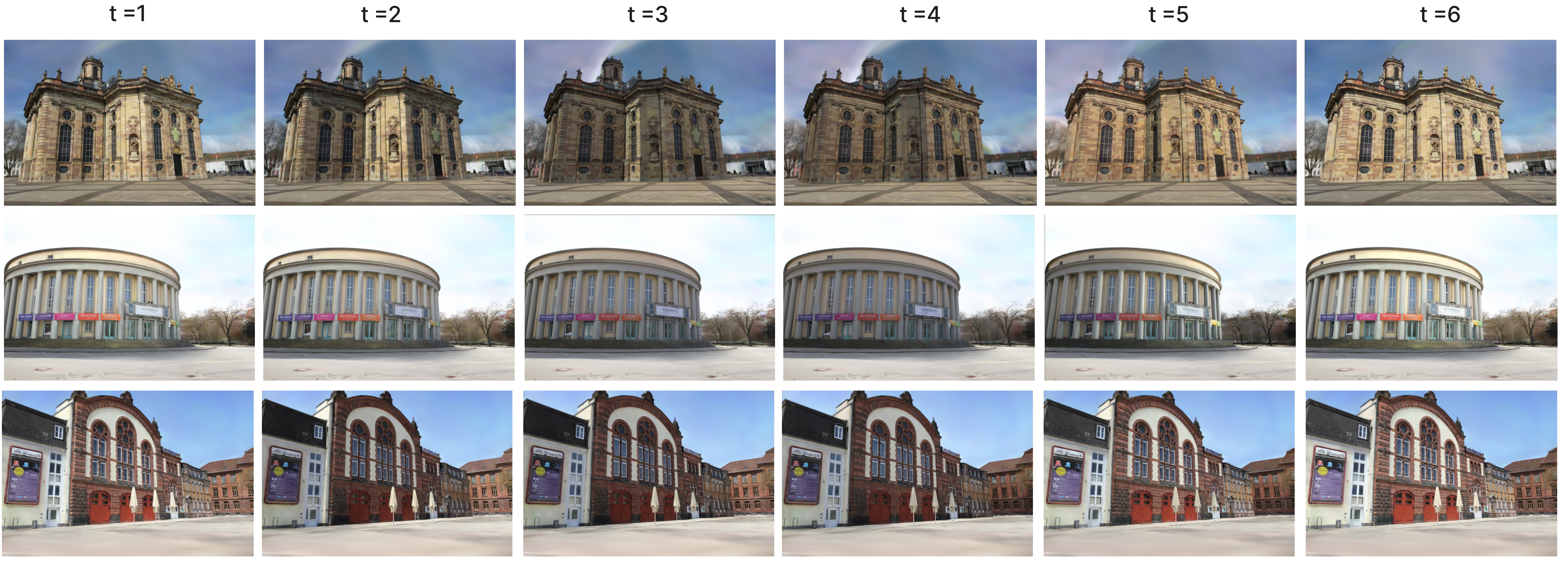}
    \caption{\textbf{Relighting with Light Source Translation.} Frames $t=1 \dots 6$ show light translation. MR-GS ensures coherent shading with smooth cast shadows and shifting specularities.}
    \label{fig:light_translation}
\end{figure}

\begin{table}[h!]
\vspace{-3mm}
\centering
\caption{Comparison of training time and rendering speed, measured on an RTX 2080 Ti GPU.}
\vspace{3mm}
\label{tab:performance_comparison}
\resizebox{0.7\linewidth}{!}{
\begin{tabular}{l c c c}
\toprule
Methods & Training Time & FPS \\
\midrule
NeuSky & 16h & 0.004 \\
LumiGauss & 50m & 53 \\
Ours & 30m & 130 \\
\bottomrule
\end{tabular}}
\end{table}

\vspace{-6mm}
\section{Experimental Results}

\begin{table*}[!h] %
\centering
\vspace{-3mm}   
\caption{Quantitative comparison between MR-GS with SOTA methods. The \best{best} and \secbest{second-best} results are highlighted for each group. The * sign denotes our reproduced results, $\mathit{d/s}$ denotes training result on the $4\times$ down-sampled images.}
\label{tab:sota_comparison}
\resizebox{0.9\textwidth}{!}{
\begin{tabular}{l | c c c c | c c c c | c c c c}
\toprule
\multirow{3}{*}{Method} & \multicolumn{4}{c|}{Lwp} & \multicolumn{4}{c|}{Lk2} & \multicolumn{4}{c}{St} \\
\cmidrule(lr){2-5} \cmidrule(lr){6-9} \cmidrule(lr){10-13}
& PSNR↑ & MSE↓ & MAE↓ & SSIM↑ & PSNR↑ & MSE↓ & MAE↓ & SSIM↑ & PSNR↑ & MSE↓ & MAE↓ & SSIM↑ \\
\midrule

SOL-NeRF~\cite{sun2023sol} & 17.58 & 0.028 & - & 0.618 & 21.23 & 0.008 & - & \best{0.749} & \best{18.18} &\secbest{0.019} & - & 0.680 \\

NeRF-OSR~\cite{rudnev2022nerf} & 16.65 & 0.024 & 0.114 & 0.501 & 18.72 & 0.014 & 0.090 & 0.468 & 15.43 & 0.029 & 0.133 & 0.517 \\

SR-Tensor~\cite{chang2024fast} & 17.30 & 0.021 &\secbest{0.096} & 0.542 & 15.43 & 0.030 & 0.111 & 0.632 & 16.74 & 0.024 & \secbest{0.093} & 0.653 \\

LumiGauss~\cite{kaleta2025lumigauss} & 18.01 & 0.017 &\secbest{0.096} &\secbest{0.778} & 19.59 & 0.012 &\secbest{0.085} & 0.700 & 17.02 & 0.021 & 0.107 &\secbest{0.729} \\

NeuSky~\cite{gardner2024sky} &\secbest{18.31} &\secbest{0.016} & - & - & \best{22.50} & \best{0.005} & - & - & 16.66 & 0.023 & - & - \\

NeuSky*~\cite{gardner2024sky} & 17.31 & 0.020 & 0.107 & 0.646 & 17.92 & 0.018 & 0.103 & 0.426 & 13.82 & 0.046 & 0.160 & 0.476 \\

Ours & \best{19.81} & \best{0.013} & \best{0.080} & \best{0.807} &\secbest{22.28} &\secbest{0.006} & \best{0.059} &\secbest{0.742} &\secbest{17.96} & \best{0.016} &\best{0.091} & \best{0.754} \\

\midrule

NeRF-OSR (d/s)~\cite{rudnev2022nerf} & 17.38 & 0.021 & 0.106 & 0.576 & 19.86 & 0.011 & 0.080 & 0.626 & 15.83 & 0.026 & 0.128 & 0.556 \\

LumiGauss (d/s) ~\cite{kaleta2025lumigauss} &\secbest{18.40} &\secbest{0.016} &\secbest{0.094} &\secbest{0.746} &\secbest{20.22} &\secbest{0.010} &\secbest{0.078} &\secbest{0.780} &\secbest{17.24} &\secbest{0.020} &\secbest{0.105} &\secbest{0.715} \\

NeuSky (d/s)*~\cite{gardner2024sky} & 17.91	&0.018	&0.100&	 0.711&	18.66&	0.016	&0.096	&0.474	&14.14	&0.043	&0.156	&0.363 \\

Ours (d/s) & \best{19.73} & \best{0.014} & \best{0.082} & \best{0.779} 
& \best{24.03} & \best{0.004} & \best{0.048} & \best{0.795} 
& \best{18.40} & \best{0.015} & \best{0.087} & \best{0.754} \\

\bottomrule
\end{tabular}}
\end{table*}

\vspace{-2mm}
\subsection{Dataset, metrics \& baslines.}
Following \cite{rudnev2022nerf, kaleta2025lumigauss}, we evaluate MR-GS on 3 scenes of NeRF-OSR dataset \cite{rudnev2022nerf}: Landwehrplatz (Lwp), Ludwigskirche (Lk2), and Staatstheater (St). We report PSNR, MSE, MAE, and SSIM metrics on original and $4\times$ down-sampled resolutions, with sky and transient objects masked out, focusing only on the main scene. 
We evaluate it against NeRF-based methods \cite{rudnev2022nerf, sun2023sol}, TensoRF baseline \cite{chang2024fast} and recent SOTA methods \cite{kaleta2025lumigauss, gardner2024sky}. 
For all experiments, we empirically set the number of light sources $N$ to be 10,
and train our framework for 30k iterations ($\sim$ 30 minutes) on a RTX 2080 Ti.
Further details about network architecture, training process and additional results, are provided in our supplemental materials.

\begin{figure}[!h]
    \vspace{-3mm}
    \centering
    \includegraphics[width=0.9\linewidth, height=3.5cm]{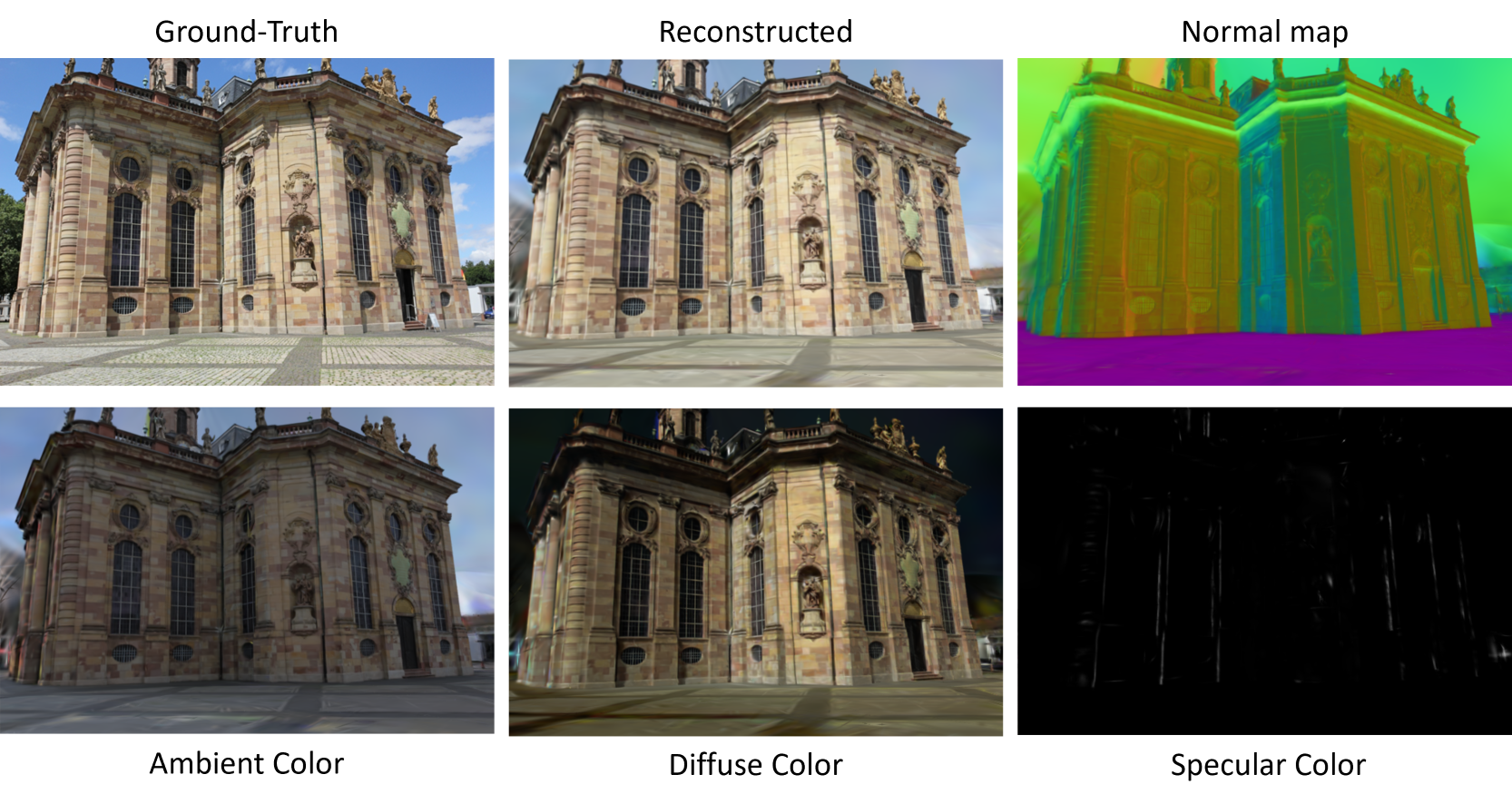}
    \vspace{-3mm}
    \caption{\textbf{Intrinsic Decomposition.} 
    MR-GS successfully reconstructs the input view and scene geometry (top row), while three decomposed Phong components (bottom row) show their distinct, meaningful contributions to the final color. 
    }
    \label{fig:decomposition}
    \vspace{-3mm}
\end{figure}

\begin{table}[!h]
\vspace{-4mm}
\centering
\caption{Ablation study of proposed regularizations on the \textbf{Lwp scene}. The \best{best} results are highlighted.}
\label{tab:ablation_study_1scene}
\resizebox{0.9\linewidth}{!}{
\begin{tabular}{l | c c c | c c c c} 
\toprule
Exp. & $\mathcal{L}_\text{var}$ & $\mathcal{L}_\text{white}$ & $\mathcal{L}_\text{normal}$ & PSNR $\uparrow$ & MSE $\downarrow$ & MAE $\downarrow$ & SSIM $\uparrow$ \\
\midrule
1 & & & & 19.53 & 0.014 & 0.085 & \best{0.780} \\
2 & $\checkmark$ & & & 19.63 & 0.014 & 0.082 & 0.767 \\
3 & $\checkmark$ & $\checkmark$ & & 19.44 & 0.014 & 0.083 & 0.770 \\
4 & $\checkmark$ & $\checkmark$ & $\checkmark$ & \best{19.73} & \best{0.014} & \best{0.082} & 0.779 \\
\bottomrule
\end{tabular}
}
\vspace{-6mm}
\end{table}

\vspace{-3mm}
\subsection{Quantitative Comparison}
\cref{tab:sota_comparison} shows that our method achieves superior performance to SOTA methods, demonstrating the suitability of the Phong model and Multi-Light representation in capturing real-world illumination. 
Efficiency-wise, \cref{tab:performance_comparison} shows that our method achieves real-time rendering at 130 FPS, approximately $2.45\times$ faster than LumiGauss thanks to our lightweight Phong Gaussian and Multi-Light models, avoiding expensive computation of Env Maps.

\vspace{-3mm}
\subsection{Qualitative Comparison}
\noindent\textbf{Reconstruction Results.}
Qualitative comparison with recent SOTA methods ~\cite{kaleta2025lumigauss, gardner2024sky} is shown in \cref{fig:reconstruction}.
LumiGauss suffers from color mismatch due to low-degree SH, whereas NeuSky produces oversmoothed, blurry results from its neural-based backbone.
In contrast, MR-GS produces accurate relighting results consistent with the ground-truth.

\begin{figure}[!ht]
    \centering
    \includegraphics[width=\linewidth]{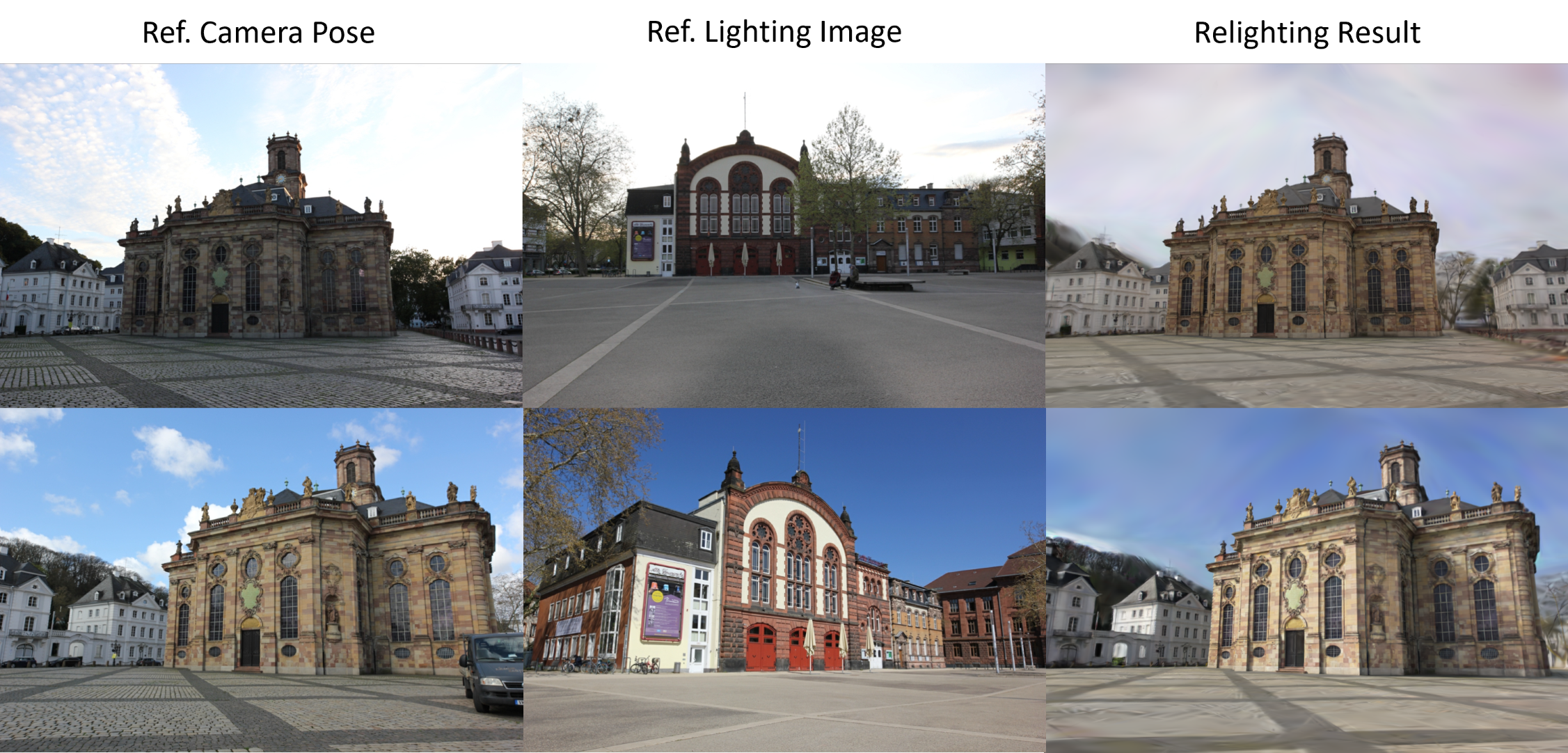}
    \caption{\textbf{Cross-scene Relighting.} From left to right: target camera pose, reference image used for light estimation, and our final relighted scene. MR-GS can estimate lighting from novel-scene references to faithfully relight the target scene.}
    \label{fig:relighting_transfer}
\end{figure}

\noindent\textbf{Realistic Relighting.} \cref{fig:light_translation} shows that MR-GS produces smooth, temporally consistent shading under light rotation, with sharp highlights and stable shadows free of flicker or color shift. Furthermore, our lighting estimation enables realistic cross-scene transfer by estimating lighting from reference images of novel scenes to relight trained scenes (\cref{fig:relighting_transfer}).

\noindent\textbf{Intrinsics Decomposition.}
As visualized in \cref{fig:decomposition}, MR-GS successfully explain illumination via meaningful physical components: the ambient term captures low-frequency global tone, the diffuse term models directional shading, and the specular term isolates view-dependent highlights on reflective surfaces like windows and roofs.

\vspace{-8mm}
\subsection{Ablation Study}
\label{sec:ablation}

\noindent\textbf{Physics-aware Regularization.} 
We provide an ablation study on our proposed regularizations in \cref{tab:ablation_study_1scene}. 
The baseline configuration yields the lowest performance due to the lack of sufficient physical constraints on the lighting estimation. Incorporating these regularizations effectively mitigates lighting deviations and prevents degenerate material estimations during unconstrained training, significantly enhancing the quality of the material-lighting disentanglement.

\noindent\textbf{Number of light sources.}
The number of light sources $N$ determines the balance between lighting expressiveness and optimization stability. As shown in \cref{tab:ablation_light_number}, insufficient sources ($N \in \{1, 5\}$) fail to capture the lighting distribution, while excessive sources ($N=25$) introduce complexity that degrades estimation quality. We observe that the optimal $N$ scales with scene complexity, and empirically adopt $N=10$ for all experiments for the best balance across scenes.

\vspace{-5mm}
\begin{table}[!h]
\centering
\caption{\textbf{Impact of light source count $N$}. Metrics are averaged over NeRF-OSR, with \best{best} and \secbest{second-best} results highlighted.}
\vspace{3mm}
\label{tab:ablation_light_number}
\resizebox{0.65\linewidth}{!}{ %
\begin{tabular}{c c c c c}
\toprule
$N$ & PSNR $\uparrow$ & MSE $\downarrow$ & MAE $\downarrow$ & SSIM $\uparrow$ \\
\midrule
1 & 18.12 & 0.016 & 0.100 & 0.738 \\
5 & 19.66 & 0.013 & 0.080 & 0.761 \\
10 & \best{20.72} & 0.013 & \best{0.072} & \secbest{0.776} \\
15 & \secbest{20.69} & \best{0.011} & 0.080 & \best{0.777} \\
20 & 20.54 & \best{0.011} & \best{0.072} & 0.772 \\
25 & 19.80 & 0.013 & 0.082 & 0.762 \\
\bottomrule
\end{tabular}
} %
\end{table}

\vspace{-6mm}
\section{Conclusion and Discussions }
\vspace{-1mm}
\label{sec:discussion}

We present MR-GS, a framework achieving SOTA results and real-time relighting for in-the-wild scenes. By incorporating the Phong Reflection model with Multi-Light approximation, MR-GS enables clear material-illumination decomposition and highly controllable lighting for applications such as interactive material editing and cross-scene lighting transfer.

While demonstrated in this paper with the Blinn-Phong model for efficiency, our Multi-Light approximation is fundamentally model-agnostic, allowing seamless integration into any reflectance models such as the Rendering Equation \cite{kajiya1986rendering}, serving as a more expressive alternative to Env Maps. Additional results demonstrating this versatility are provided in the supplementary material.
Despite its strengths, the current framework still struggles with complex specularities on highly reflective surfaces, and the absence of explicit shadow modeling may result in "baked" artifacts. Future research will explore auxiliary lighting cues and explicit shadow mechanisms to improve the material-lighting disentanglement.

\vspace{1em}
\noindent\textbf{Acknowledgments}. This work was financially supported in part (project number: 112UA10019) by the Co-creation Platform of the Industry Academia Innovation School, NYCU, under the framework of the National Key Fields Industry-University Cooperation and Skilled Personnel Training Act, from the Ministry of Education (MOE) and industry partners in Taiwan. It also supported in part by the National Science and Technology Council, Taiwan, under Grant NSTC-115-2634-F-A49-011-, NSTC-114-2218-E-A49-024-, Grant NSTC-112-2221-E-A49-089-MY3, Grant NSTC-115-2425-H-A49-001, Grant NSTC-114-2622-E-A49-027, Grant NSTC-112-2221-E-A49-092-MY3, and in part by the Higher Education Sprout Project of the National Yang Ming Chiao Tung University and the Ministry of Education (MOE), Taiwan. It is also partly supported by MediaTek Inc., Hon Hai Research Institute, and Industrial Technology Research Institute. (Corresponding author: Ching-Chun Huang.)

\bibliographystyle{IEEEbib}
\bibliography{refs}

\includepdf[pages=-]{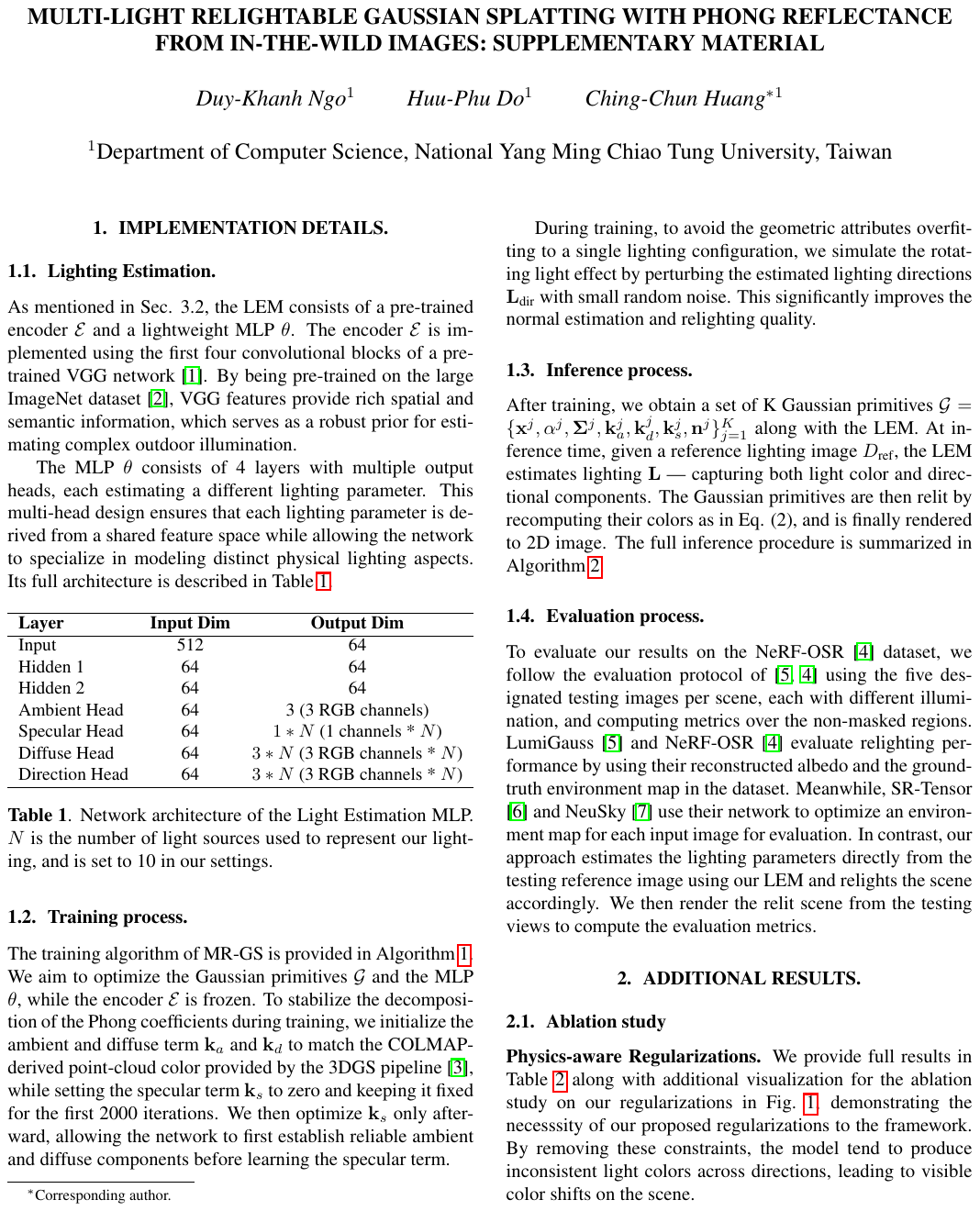}

\end{document}